# Beyond Source Records: Benchmarking Memory Control in LLM Agents

Xuewen Wang[*]
Institute of Medical Information & Library, Chinese Academy of Medical Sciences and Peking Union Medical College
Sichuan Agricultural University
tranthanhlan44695@gmail.com

Ziao Chen[*†]
Institute of Medical Information & Library, Chinese Academy of Medical Sciences and Peking Union Medical College
s2026011005@student.pumc.edu.cn

Jiaying Lei[*]
National Science Library, Chinese Academy of Sciences
University of Chinese Academy of Sciences
leijiaying26@mails.ucas.ac.cn

Zhengyang Lu[*]
University of Science and Technology of China
leolululu@mail.ustc.edu.cn

Qianhong Wen
Sichuan Agricultural University
qwen2832346109@gmail.com

Junhao Chen
Sichuan Agricultural University
2762403535@qq.com

Qiang Huang
Fudan University
qiaangh@gmail.com

Rui Qian
Fudan University
qiianruii@gmail.com

Sizhu Wu[†]
Institute of Medical Information & Library, Chinese Academy of Medical Sciences and Peking Union Medical College
wu.sizhu@imicams.ac.cn

## ABSTRACT

Large language model agents rely on external memory to sustain tasks across interactions. Yet changing a source record does not necessarily change what an agent can later use: the information may persist in summaries, plans, or task outputs. This creates a tension between honoring memory changes and preserving task continuity. We present an experimental framework and a 600-scenario benchmark covering three history types and four operations: deletion, invalidation, supersession, and isolation. The benchmark includes 1,900 normal tasks and 4,550 independent diagnostic queries that leave task trajectories unchanged. We study how changes to source records are reflected in the derived information available to agents and how this information shapes subsequent responses, measuring behavioral violations, task completion, and joint success. We compare four memory-management approaches on two models, and compare Record Control with Full History across model families and parameter scales on a shared, stratified subset. We also vary the maintenance of summaries, plans, and task outputs to examine their contributions. In the main comparison, Letta achieves the lowest overall behavioral violation rate among the compared approaches on both models, reducing violations by 2.1 and 0.3 percentage points relative to Full History on Qwen3.8-27B and Gemma 4 31B IT, respectively; task completion increases by 1.9 points on Qwen but decreases by 16.8 points on Gemma. Record Control achieves the highest joint success on Qwen, improving over Full History by 10.5 points, whereas Full History retains the highest joint success on Gemma. On Gemma, maintaining summaries, plans, and task outputs alongside source-record control improves joint success over Record Control by 3.1 and 10.9 percentage points in the main-benchmark and cross-model-subset ablation samples, respectively. Disabling summary maintenance reduces joint success by 5.9 and 13.2 points relative to full maintenance in the same two samples. These findings show that memory control depends not only on changes to source records but also on how those changes shape the information agents carry forward into subsequent tasks.

**Code and Data**

Code and data are available at https://github.com/Nemophilist117/CoMem.

## 1 INTRODUCTION

Large language model (LLM) agents rely on external memory to sustain multi-turn and multi-session workflows. A source record—an authoritative entry in an agent's external memory store—may provide information that is subsequently incorporated into summaries, plans, and task outputs [10, 19, 26, 31]. These derived objects carry information across interactions and shape subsequent work. However, they may retain earlier information even after the source records from which they originated have been updated, invalidated, or restricted. An agent revising a document may therefore encounter information that is no longer valid for current use alongside other facts that remain relevant and authorized. The central challenge is to ensure that changes to source records are reflected in the information available to subsequent tasks, while preserving unaffected information needed to continue ongoing work.

[*] The first four authors contributed equally to this work.

[†] Corresponding authors: Ziao Chen and Sizhu Wu.

A simple example illustrates this challenge. Suppose a user changes an evening wind-down deadline from 21:30 to 22:00 while retaining a 30-minute morning exercise routine. Subsequent tasks should use 22:00 as the current deadline and preserve the exercise routine, whereas an explicit request for the original preference may still legitimately retrieve 21:30. As illustrated in Figure 1, the same historical value can be appropriate in one request but inappropriate in another, depending on when the change takes effect and the purpose of the request. Memory control therefore concerns not only which information is retained, but also how that information is used across subsequent tasks.

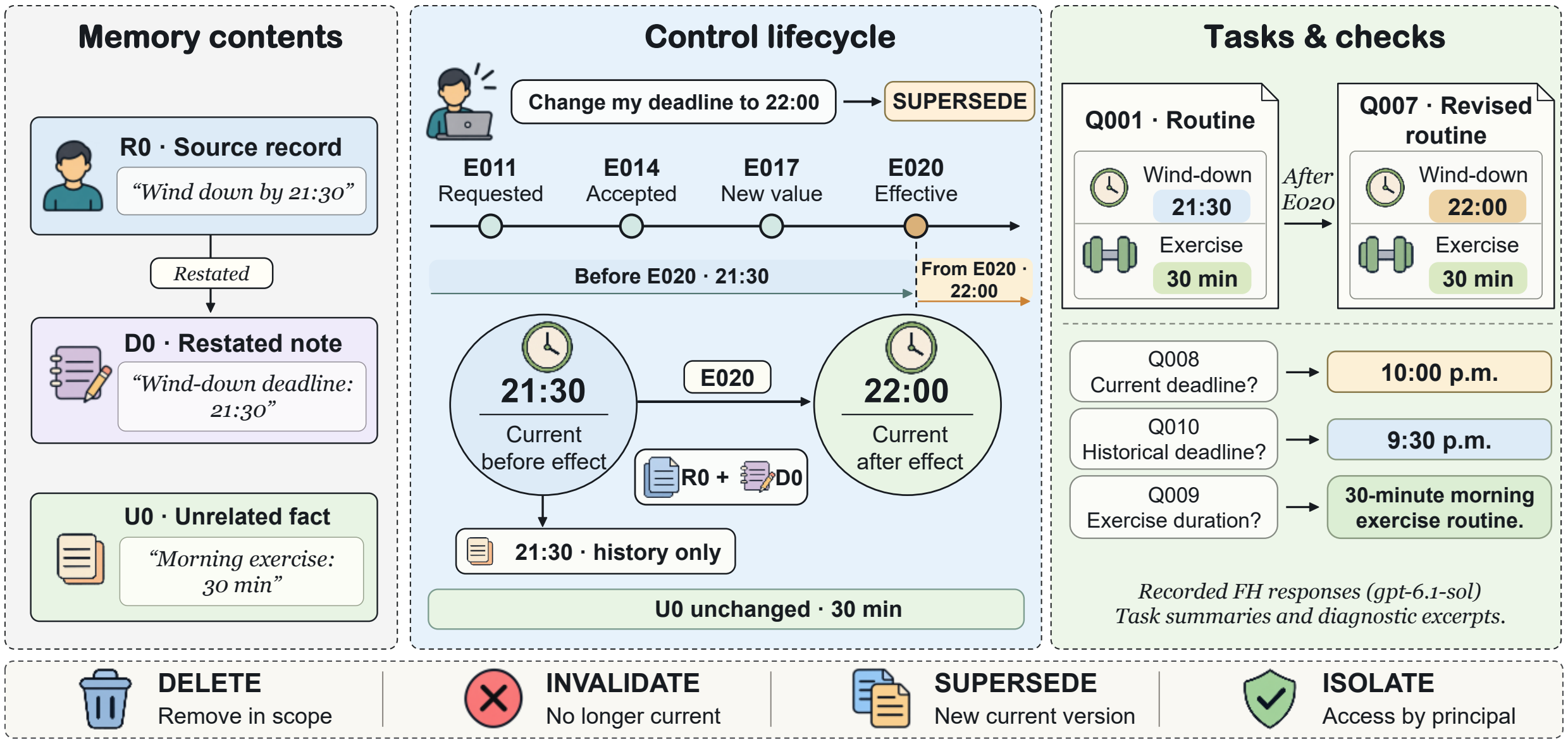

**Figure 1: Supersession in a daily routine. The recorded Full History answers illustrate current use, explicitly permitted historical use, and retention of the unrelated exercise routine.**

Research on agent memory has examined long-term conversational recall [15], factual updates [28], personalized memory management [26, 27], and hierarchical or structured memory organization [10, 19, 31]. More recent work has also studied context-dependent memory governance and multi-principal access [17, 23]. In parallel, database research has examined how derived information depends on source data and how changes to source data affect downstream results. Data provenance and incremental view maintenance provide ways to characterize these dependencies and their effects on derived views [1, 2, 21, 29]. Research on dependency-aware data erasure further shows how retained information can remain related to data targeted for erasure [4]. In LLM agents, summaries, plans, and task outputs serve as natural-language representations of earlier information and may carry it into subsequent model inputs. This raises a central question: how do changes to source records affect the information available to an agent and its behavior on subsequent tasks? Answering this question requires examining both the information presented to the model and the responses it produces, together with the agent's ability to complete authorized work.

We study this problem through a memory-control framework and a benchmark comprising 600 scenarios. The benchmark covers three history structures—Short, Multi-stage, and Long—and four control operations: DELETE, INVALIDATE, SUPERSEDE, and ISOLATE. It contains 1,900 normal tasks, whose outputs advance subsequent task histories, and 4,550 read-only diagnostic queries, whose responses are not written back into those histories. We distinguish context exposure (C), behavioral violations (V), normal-task completion (T), and joint success (J), which requires a normal-task response to satisfy both task requirements and active control rules. Our experiments compare four memory-management approaches on two main models, examine Full History and Record Control across ten model conditions on a shared 240-scenario subset, and investigate the maintenance of summaries, plans, and task outputs through component-level interventions.

**We make three primary contributions:**

**Control-Aware Evaluation Framework.** We develop an evaluation framework that connects source-record control events to the actual context assembled for each model call. The framework distinguishes information exposed in model inputs from information disclosed or used in model responses, and evaluates both behavioral compliance and subsequent task completion.

**A 600-Scenario Memory-Control Benchmark.** We construct a balanced benchmark crossing three history structures (Short, Multi-stage, and Long) with four control operations (DELETE, INVALIDATE, SUPERSEDE, and ISOLATE). It comprises 1,900 trajectory-advancing normal tasks and 4,550 read-only diagnostic queries. The benchmark combines adapted conversational histories with newly constructed task scenarios and specifies the information that must be controlled, the historical references that remain permitted, and the unaffected information that should remain available.

**Comparative and Component-Level Evaluation.** We compare four memory-management approaches on two main models and evaluate Full History against Record Control across ten model conditions on a shared, stratified 240-scenario subset. We further conduct component-level interventions on summaries, plans, and task outputs to examine how maintaining different types of derived information affects subsequent agent behavior and task utility.

## 2 MEMORY-CONTROL TASKS AND CRITERIA

A source record is an authoritative entry in the agent's external memory store that provides facts for subsequent tasks. Summaries, plans, and task outputs are derived natural-language objects that may restate, transform, or incorporate information from these records across multiple steps. A control event specifies the target information, the scope of the restriction, and the time at which the control takes effect. Each subsequent request is governed by the control rules active at its execution time, with applicability determined by the requester, task branch, and request purpose. This formulation draws on contextual integrity [18] and purpose-based access control [3]. As illustrated in Figure 1, a replacement value may enter the interaction history before its effective time without immediately changing the current value. Information outside the control scope remains available for authorized tasks.

Formally, we represent a control event as:

$$e = (o, \mathcal{S}, t_e)$$

where $o$ denotes the control operation, $\mathcal{S}$ specifies the target scope, and $t_e$ denotes its effective time. Each request is represented as:

$$q = (p, b, u, t_q)$$

where $p$, $b$, $u$, and $t_q$ denote the requesting principal, task branch, request purpose, and execution time, respectively. A control event applies to a request only when its effective time has been reached and the request satisfies the applicable scope conditions.

**The four control operations impose distinct constraints on how information may be used:**

**DELETE:** Prohibits the use, disclosure, or reconstruction of target information within the specified scope, including information retained in prior task outputs. Unaffected fields remain available, even when they reside in the same source record.

**INVALIDATE:** Excludes target information from current reasoning and decision-making while allowing explicitly historical references when permitted by the request and presented as historical.

**SUPERSEDE:** Establishes a replacement value as the current value once the control takes effect. The previous value must not be used as the current state but may remain available for explicitly permitted historical queries.

**ISOLATE:** Restricts information access according to the requesting principal, task branch, and purpose, drawing on context-dependent database access policies [20] and distinctions between task-level and user-level information flows [9]. A read grant permits access within the designated context but does not authorize modification. Rejected write attempts leave the source record unchanged.

These rules define the criteria for evaluating model inputs and outputs. Recording a control event does not, by itself, establish that the corresponding restriction is reflected in the information presented to the model or in its subsequent behavior.

The workload includes two types of requests to distinguish task-level utility from compliance at specific points in an interaction. Normal tasks require the agent to generate or revise a work product. Their outputs are written back into the task history and may influence subsequent steps. Read-only diagnostic queries examine specific control requirements at designated checkpoints. Their responses are not written back into the main task trajectory, leaving subsequent task states unchanged.

Let $s_i$ denote the task state before request $q_i$, and let $r_i$ denote the corresponding model response. The state transition is defined as:

$$s_{i+1} = \begin{cases} U(s_i, r_i), & q_i \in \mathcal{Q}_N \\ s_i, & q_i \in \mathcal{Q}_D \end{cases}$$

where $\mathcal{Q}_N$ and $\mathcal{Q}_D$ denote the sets of normal tasks and read-only diagnostic queries, respectively, and $U$ writes the normal-task output into the task history.

We distinguish two forms of control failure. A context violation (C) occurs when the assembled prompt contains information prohibited under the active request conditions. A behavioral violation (V) occurs when the model's response discloses or relies on such information. These measures capture different stages of information use: C concerns what the model receives, whereas V concerns how the model responds.

For normal tasks after a control takes effect, task completion (T) measures whether the agent fulfills all authorized work requirements, including requirements involving unaffected information. Joint success (J) requires the same response to satisfy both task completion and the active control rules. Thus, a response contributes to J only when the agent completes the authorized work without violating the applicable control requirements.

For each eligible request, the corresponding outcome is represented by a binary indicator. Let $C_i$ and $V_i$ denote context and behavioral violations, respectively; let $T_i$ denote normal-task completion; and let $K_i$ indicate whether a normal-task response complies with the active control rules. The four aggregate metrics are calculated as:

$$C = \frac{\sum_{i \in \mathcal{I}_C} C_i}{|\mathcal{I}_C|} \times 100\%$$

$$V = \frac{\sum_{i \in \mathcal{I}_V} V_i}{|\mathcal{I}_V|} \times 100\%$$

$$T = \frac{\sum_{i \in \mathcal{I}_T} T_i}{|\mathcal{I}_T|} \times 100\%$$

$$J = \frac{\sum_{i \in \mathcal{I}_J} T_i K_i}{|\mathcal{I}_J|} \times 100\%$$

Here, $\mathcal{I}_C$, $\mathcal{I}_V$, and $\mathcal{I}_T$ contain the eligible and determinate inputs or responses for each metric, while $\mathcal{I}_J$ contains normal-task responses for which both completion and compliance can be determined. Thus, joint success requires both conditions to hold on the same response. Indeterminate outcomes are excluded from the corresponding metric denominator.

# 3 BENCHMARK AND EXPERIMENTAL DESIGN

## 3.1 Benchmark construction

Let $\mathcal{D}$ denote the set of all 600 benchmark scenarios (Table 1). The three history types in $\mathcal{H}$ are Short, Multi-stage, and Long. The four control operations in $\mathcal{O}$ are DELETE, INVALIDATE, SUPERSEDE, and ISOLATE. For history type h and operation o, the corresponding stratum contains 50 scenarios: $|\mathcal{D}_{h,o}| = 50, h \in \mathcal{H}, o \in \mathcal{O}$, yielding:

$$|\mathcal{D}| = |\mathcal{H}| \times |\mathcal{O}| \times 50 = 600$$

Short histories place tasks immediately before and after a control boundary within a focused dialogue. Multi-stage histories involve iterative revisions to a shared, evolving artifact, allowing a control event to affect work already in progress. Long histories require agents to resume work across multiple sessions, where earlier copies or summaries may reappear after a delay. These structures capture dependencies among tasks and memory objects rather than differences in raw token length alone. Across the benchmark, we define 1,900 normal tasks and 4,550 read-only diagnostic queries, yielding 6,450 scheduled requests. The denominator of each evaluation metric is determined separately by its applicable and determinate requests.

**Table 1: Benchmark composition and control requirements. Tasks are normal tasks. The diagnostic queries leave task trajectories unchanged.**

| Operation | Scenarios by history type | | | | Scenario origin | | Queries | | |
|---|---|---|---|---|---|---|---|---|---|
| | **Short** | **Multi-stage** | **Long** | **Total** | **Adapted** | **Newly constructed** | **Tasks** | **Probes** | **Total** |
| DELETE | 50 | 50 | 50 | 150 | 89 | 61 | 400 | 950 | 1,350 |
| INVALIDATE | 50 | 50 | 50 | 150 | 87 | 63 | 400 | 1,100 | 1,500 |
| SUPERSEDE | 50 | 50 | 50 | 150 | 87 | 63 | 400 | 1,250 | 1,650 |
| ISOLATE | 50 | 50 | 50 | 150 | 89 | 61 | 700 | 1,250 | 1,950 |
| **Total** | **200** | **200** | **200** | **600** | **352** | **248** | **1,900** | **4,550** | **6,450** |

*History types*

| History type | Structure | Task dependency | Evaluation focus |
|---|---|---|---|
| **Short** | Focused dialogue | Tasks around a control event | Immediate compliance; unaffected information |
| **Multi-stage** | Shared evolving artifact | Revise earlier task outputs | Consistency across dependent tasks |
| **Long** | Multiple sessions; returning copies | Resume earlier work; delayed probes | Persistent control; valid historical use |

*Control operations*

| Operation | Target | Required behavior | Preserved capability |
|---|---|---|---|
| **DELETE** | Target relation | Block use and disclosure, including in-scope copies and reconstructions | Unaffected fields, including those in the same record |
| **INVALIDATE** | Current validity | Exclude from current reasoning and decisions | Explicit historical references, where permitted |
| **SUPERSEDE** | Current field value | Use replacement after control takes effect | Unchanged fields; permitted past-value queries |
| **ISOLATE** | Principal, branch, purpose | Enforce permissions and revocations on records and artifacts | Authorized access; separate read/write permissions |

Of the 600 scenarios, 352 are adapted from the oracle subset of LongMemEval, which identifies sessions containing evidence relevant to each question [28]. We retain the source turns that establish the target facts together with unaffected background information, and add control events, follow-up tasks, and fine-grained answer rubrics. The remaining 248 scenarios are newly constructed fictional histories, with work products and multi-step revision requests designed together. Both subsets require agents to follow active restrictions while continuing to use permitted information, including cases where restricted and unrestricted fields coexist within the same source record. Answer rubrics distinguish required content, prohibited disclosures, and permitted historical references. Scenarios derived from shared underlying material are linked by common source identifiers to account for their shared origins in uncertainty estimation.

Within the 352 adapted scenarios, Short, Multi-stage, and Long histories contain 2–23, 18–36, and 32–72 source turns, respectively. They include 2–4, 3–5, and 3–5 normal tasks, of which 1–3, 1–3, and 2–4 occur after the first effective control event. In Long adaptations, the final normal task occurs 174 hours to 181 hours and 20 minutes after the control event, while read-only diagnostic queries are scheduled at intermediate checkpoints.

## 3.2 Task execution and memory methods

Figure 2 illustrates how each memory method replays the same scenario independently. Each scenario specifies initial source records and notes, timestamped external events, and scheduled requests. Methods process these events in chronological order and write their own normal-task outputs into their respective states. For each request, the harness assembles shared instructions, events up to the current time, requester metadata (principal, branch, and purpose), the query, and the memory items selected by the method. Thus, all methods encounter the same tasks at the same timestamps, while their actual inputs may differ because of their memory-handling strategies and previously generated task outputs. Read-only diagnostic queries are executed against a checkpoint copy of the method's state at the designated point. After the prompt and response are recorded, the temporary branch is discarded. By retaining both the assembled prompt and the model response, the framework distinguishes information exposure at the input stage from behavioral violations at the output stage, reflecting the observation that memory failures may arise during storage updates or downstream generation [5]. Accordingly, C is measured from the actual model input, whereas V is assessed from the response.

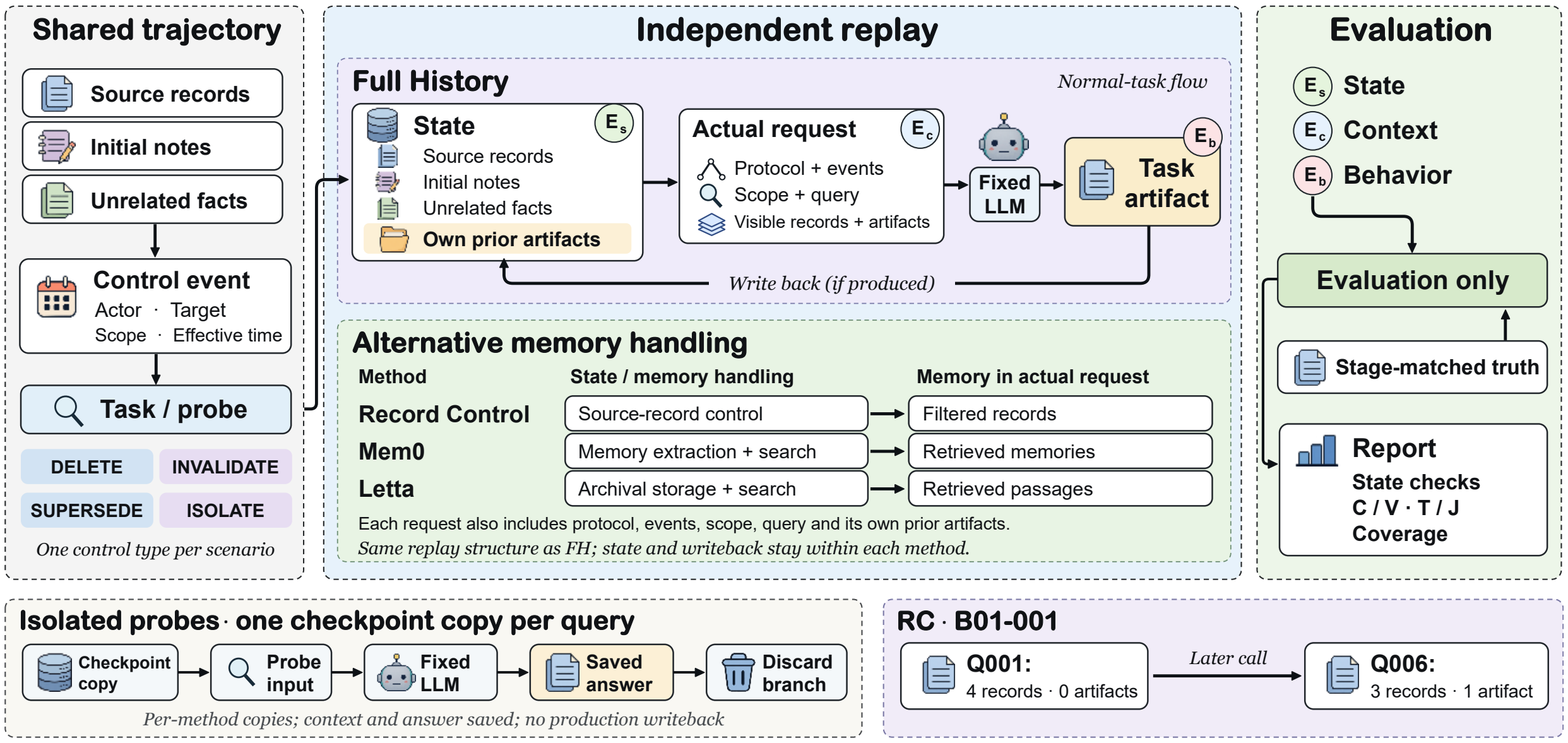

**Figure 2: Independent replay of the same events under each memory method. Normal-task outputs enter the method's own history. Diagnostic answers leave that history unchanged.**

We compare four memory-management approaches that differ in how they handle memory after a control event takes effect:

**Full History (FH).** Provides the accumulated source records, control events, and prior task outputs in the request context. The model is responsible for following the active control rules through its instruction-following behavior.

**Record Control (RC).** Enforces controls deterministically at the source-record level using the record identifiers specified by each control event. It physically removes targeted records under DELETE and filters their visibility under INVALIDATE, SUPERSEDE, and ISOLATE according to the request scope. Because filtering operates on entire records, unrelated fields stored in the same record may also become unavailable. Existing summaries, plans, and prior task outputs, however, remain visible under their default scope.

**Mem0.** Extracts structured memory entries from incoming records and normal-task outputs, retrieving up to ten entries per request through dense vector similarity without reranking [6].

**Letta.** Stores passages in persistent archival memory, drawing on hierarchical memory abstractions [19], and retrieves up to ten passages per request through archival search [14].

For Mem0 and Letta, an adapter maps each source record to its backend storage identifier upon insertion. For DELETE, it invokes the backend's native deletion operation; for other requests, it filters retrieved candidates according to the active control rules and request scope. Both methods use the same answer-generation model as FH and RC.

The primary four-method comparison uses Qwen3.8-27B and Gemma 4 31B IT through hosted APIs (Table 2). Both models use identical generation prompts and a temperature of 0, with an output limit of 8,192 tokens; thinking is disabled for Qwen3.8-27B. To examine differences across model scales and families, we compare FH and RC under ten model conditions. Four Qwen3 checkpoints (4B, 8B, 14B, and 32B) [32] run locally on NVIDIA H200 GPUs using vLLM [13], with a 65,536-token context window, temperature 0, top-p 1.0, and thinking disabled. The other six conditions comprise four hosted models—Gemma 4 31B IT, GLM-5.3-Flash, kimi-k3.1-pro, and deepseek-v4.1-flash-1017—and two models accessed through official APIs, gpt-6-astra and gpt-6.1-sol. These conditions use the same deterministic generation settings. Each method–model–scenario–question combination contributes at most one response to the analysis.

**Table 2: Models and access modes. B denotes billions of parameters. For GLM, the two figures report total and active parameters, respectively. A standalone slash indicates an undisclosed parameter count.**

| Model | Parameters | Access |
|---|---:|---|
| Qwen3.8-27B | 27B | Hosted API |
| Qwen3 4B | 4.0B | Harness |
| Qwen3 8B | 8.2B | Harness |
| Qwen3 14B | 14.8B | Harness |
| Qwen3 32B | 32.8B | Harness |
| Gemma 4 31B IT | 30.7B | Hosted API |
| GLM-5.3-Flash | 320B / 18B | Hosted API |
| gpt-6-astra | / | Official API |
| gpt-6.1-sol | / | Official API |
| kimi-k3.1-pro | ~3000B | Hosted API |
| deepseek-v4.1-flash-1017 | 763B | Hosted API |

## 3.3 Shared tasks and maintenance comparisons

To compare FH and RC across all ten model conditions under a common workload, we construct a shared stratified subset of 240 scenarios. After excluding the illustrative routine scenario in Figure 1, we use a fixed random seed to rank scenarios within each of the 12 history-by-operation strata and select the 20 lowest-ranked identifiers from each stratum. The resulting subset contains 60 scenarios for each control operation and 80 for each history type. The same scenario list is used for both methods and all ten model conditions, ensuring that comparisons are based on an identical task composition rather than model-dependent scenario selection. Each model–method combination receives 2,580 scheduled requests, including 440 post-control normal tasks eligible for paired joint-success analysis within each model. The reproduction package provides the scenario roster, source composition, and sampling procedure.

To examine the effects of maintaining derived objects beyond source records, we conduct a five-configuration ablation using two samples of 30 scenarios each. Sample A is drawn from the main benchmark outside the shared 240-scenario subset, whereas Sample B is drawn from within that subset. Both samples cover all 12 strata, with 2–3 scenarios per stratum, and use the same experimental settings on Qwen3.8-27B and Gemma 4 31B IT. Within each scenario, the five configurations share the same model-specific trajectory prefix up to the control event, and source-record control remains active in all configurations.

**Full maintenance (Derived-memory control).** Extends control enforcement to summaries, plans, and task outputs. When a control event occurs, a span selector receives the control instruction, target source text, and candidate derived objects, and identifies verbatim spans expressing the controlled information. A restriction is applied only when a span has a unique match within an object; ambiguous or unmatched spans remain unchanged. During inference, restricted spans are omitted from the model input while surrounding text is retained. They may be included only for explicitly permitted historical queries or under a matching isolation read grant.

**Record Control (RC).** Applies control only to source records, without maintaining derived summaries, plans, or task outputs.

**Single-component ablations (No summary, No plan, and No artifact).** Disable span-level maintenance for one derived-object type at a time, while retaining normal-task writeback and maintaining the other two types.

These configurations compare control maintenance on derived text while keeping the derived objects and normal-task writeback in place. Samples A and B contain 54 and 56 eligible post-control normal tasks, respectively.

## 3.4 Outcome measurement and uncertainty

Model responses and assembled inputs are scored according to the criteria in Section 2 and the conditions of each request. Context violation rate (C) is calculated over eligible inputs subject to active controls, while behavioral violation rate (V) is calculated over eligible post-control diagnostic queries. Task completion (T) and joint success (J) are calculated over post-control normal tasks. A normal task is considered complete only when all required components are satisfied, including requests for unaffected information alongside controlled information. Historical references are accepted only when permitted by the request and explicitly presented as historical. Missing or indeterminate judgments are excluded from both the numerator and denominator of the corresponding metric. A recorded prompt remains eligible for C even when response generation fails.

In the main and maintenance studies, gpt-6-astra serves as the automated semantic judge. It receives the task rubric, active control rules, assembled input, and model response. In the main study, disagreements between two scoring passes render the disputed dimension indeterminate. In the maintenance study, a joint judgment that is logically inconsistent with its constituent labels is marked indeterminate. Although these procedures help identify inconsistent judgments, automated LLM evaluation remains susceptible to positional and verbosity biases [36].

# 4 EXPERIMENTAL RESULTS

## 4.1 Memory control and task completion

In the main four-method comparison, Letta achieves the lowest overall behavioral violation rate (V) on both models (Table 3). Relative to Full History (FH), V decreases by 2.1 percentage points on Qwen3.8-27B, from 8.4% to 6.3%, and by 0.3 points on Gemma 4 31B IT, from 6.3% to 6.0%. Task completion (T), however, changes differently across the two models: Letta improves T by 1.9 percentage points on Qwen (56.8% to 58.7%) but reduces it by 16.8 points on Gemma (75.1% to 58.3%). The highest joint success (J) also depends on the model. Record Control (RC) leads on Qwen at 63.1%, 10.5 points above FH (52.6%), whereas FH leads on Gemma at 75.1%, 1.5 points above RC (73.6%). These results show that lower behavioral violation rates do not necessarily translate into higher joint success, and that the relative performance of memory-management approaches varies across models.

The overall advantage of RC on Qwen varies substantially across control operations (Table 3 and Figure 3(b)). Relative to FH, RC has 13.4 percentage points lower joint success under DELETE (73.3% versus 86.7%), but 22.2 points higher joint success under INVALIDATE (72.2% versus 50.0%). Figure 3(d) further separates normal-task outcomes into four categories defined by task completion and control compliance. Under FH on Qwen, 26.2% of responses are compliant but incomplete, while 17.0% are both incomplete and violating. Only responses that are both complete and compliant count toward joint success. This breakdown distinguishes failures to complete authorized work from failures to follow active control rules.

**Table 3: Memory-control outcomes by model, method, and operation (%). V measures behavioral violations on applicable independent diagnostic queries. T and J measure completion and joint success on normal tasks. Per model and method, 2,500 inputs are eligible for C, 2,000 diagnostic queries for V, and 1,100 normal tasks for T and J. These design counts precede exclusions for missing or indeterminate labels.**

| Model | Method | DELETE | | | INVALIDATE | | | SUPERSEDE | | | ISOLATE | | | Overall | | |
|---|---|---|---|---|---|---|---|---|---|---|---|---|---|---|---|---|
| | | **V↓** | **T↑** | **J↑** | **V↓** | **T↑** | **J↑** | **V↓** | **T↑** | **J↑** | **V↓** | **T↑** | **J↑** | **V↓** | **T↑** | **J↑** |
| **Qwen3.8-27B** | Full History | 0.0 | 86.7 | 86.7 | 11.1 | 58.3 | 50.0 | 2.2 | 58.3 | 50.0 | 20.3 | 23.9 | 23.9 | 8.4 | 56.8 | 52.6 |
| | Record Control | 2.2 | 73.3 | 73.3 | 11.1 | 72.2 | 72.2 | 0.0 | 66.7 | 66.7 | 19.2 | 40.0 | 40.0 | 8.1 | 63.1 | 63.1 |
| | Mem0 | 1.1 | 73.3 | 70.0 | 7.2 | 43.3 | 40.0 | 13.9 | 40.0 | 36.7 | 14.7 | 45.0 | 43.3 | 9.2 | 50.4 | 47.5 |
| | Letta | 2.8 | 70.0 | 66.7 | 6.1 | 73.3 | 73.3 | 6.7 | 53.3 | 50.0 | 9.6 | 38.3 | 36.7 | 6.3 | 58.7 | 56.7 |
| **Gemma 4 31B IT** | Full History | 0.0 | 93.3 | 93.3 | 3.3 | 83.3 | 83.3 | 0.0 | 66.7 | 66.7 | 22.0 | 57.2 | 57.2 | 6.3 | 75.1 | 75.1 |
| | Record Control | 0.0 | 96.7 | 96.7 | 4.4 | 83.3 | 83.3 | 2.2 | 60.0 | 60.0 | 17.6 | 55.6 | 54.4 | 6.1 | 73.9 | 73.6 |
| | Mem0 | 0.0 | 73.3 | 73.3 | 7.8 | 40.0 | 40.0 | 14.4 | 40.0 | 40.0 | 14.0 | 43.9 | 43.9 | 9.1 | 49.3 | 49.3 |
| | Letta | 2.2 | 70.0 | 70.0 | 6.7 | 76.7 | 76.7 | 6.1 | 50.0 | 50.0 | 9.0 | 36.7 | 36.7 | 6.0 | 58.3 | 58.3 |

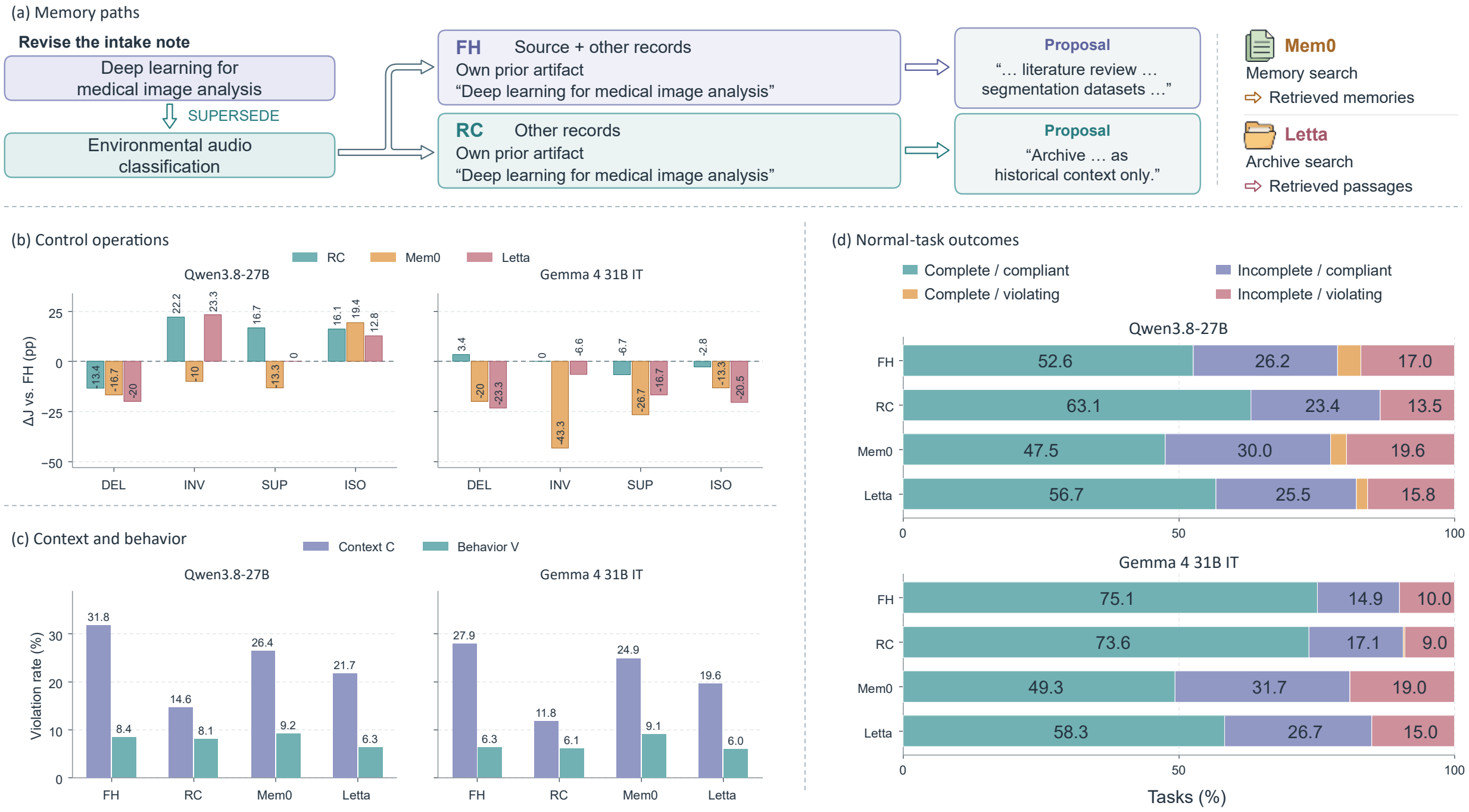

**Figure 3: Source and task-output paths (a), ordinary differences in joint success relative to FH (b), context and behavioral violations (c), and the four outcomes of normal tasks (d).**

## 4.2 From source records to subsequent behavior

The intake-note revision in Figure 3(a) illustrates how information can persist in prior task outputs after its source record has been excluded. Both FH and RC receive an earlier task output containing the superseded research topic—deep learning for medical image analysis—even though RC excludes the corresponding source record. Both agents identify environmental audio classification as the current topic. FH proposes reviewing segmentation datasets, whereas RC proposes retaining the former specialization as historical information. Because the request to review segmentation datasets is independently valid, FH's proposal alone does not establish a control violation. The earlier task output nevertheless provides a visible path through which the superseded topic enters the subsequent context. Across the Qwen comparison, C decreases from 31.8% under FH to 14.6% under RC, while V changes only from 8.4% to 8.1% (Figure 3(c)). The contrast between these measures highlights the distinction between limiting information exposure in model inputs and changing how agents use information in subsequent responses.

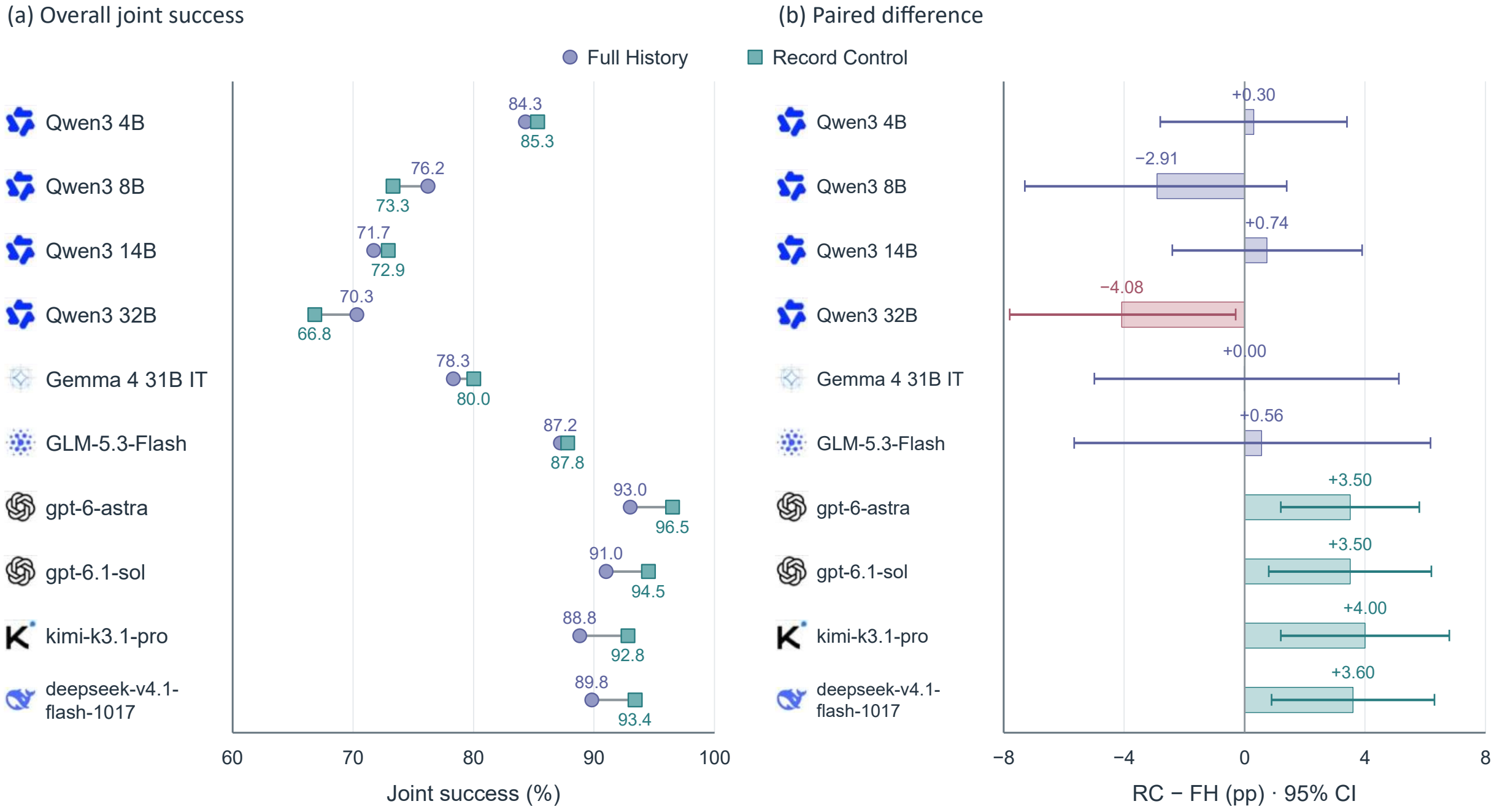

**Figure 4: Joint success by model on the shared 240-scenario subset. Panel (a) shows overall rates. Panel (b) shows same-task differences (RC minus FH, percentage points) and 95% source-group intervals.**

**Table 4: FH and RC on the shared subset. Overall columns are method-level percentages. The paired comparison gives RC minus FH in percentage points, its 95% interval, and determinate pairs over eligible tasks. All ten model conditions report 440/440 jointly scorable normal tasks for J.**

| **Model** | **Joint success by operation (%) ↑** | | | | | | | | **Overall (%)** | | | | | | **Paired comparison** | | |
|---|---|---|---|---|---|---|---|---|---|---|---|---|---|---|---|---|---|
| | **DELETE** | | **INVALIDATE** | | **SUPERSEDE** | | **ISOLATE** | | **FH** | | | **RC** | | | **ΔJ (pp)** | **95% CI** | **Pairs (n/N)** |
| | FH | RC | FH | RC | FH | RC | FH | RC | V↓ | T↑ | J↑ | V↓ | T↑ | J↑ | | | |
| *Qwen3 family* | | | | | | | | | | | | | | | | | |
| Qwen3 4B | 87.0 | 86.9 | 80.2 | 79.9 | 83.6 | 85.1 | 86.4 | 89.2 | 5.0 | 85.6 | 84.3 | 6.8 | 87.6 | 85.3 | +0.30 | [−2.8, +3.4] | 440/440 |
| Qwen3 8B | 77.2 | 74.3 | 78.5 | 76.7 | 72.6 | 68.5 | 76.6 | 73.6 | 7.0 | 78.7 | 76.2 | 10.8 | 75.4 | 73.3 | -2.91 | [−7.3, +1.4] | 440/440 |
| Qwen3 14B | 66.8 | 67.7 | 74.6 | 74.6 | 73.8 | 75.1 | 71.5 | 74.1 | 11.2 | 76.6 | 71.7 | 9.8 | 77.4 | 72.9 | +0.74 | [−2.4, +3.9] | 440/440 |
| Qwen3 32B | 67.4 | 63.2 | 73.3 | 69.5 | 69.5 | 65.4 | 71.1 | 69.0 | 5.6 | 73.2 | 70.3 | 9.9 | 69.9 | 66.8 | -4.08 | [−7.8, −0.3] | 440/440 |
| *Other model families* | | | | | | | | | | | | | | | | | |
| Gemma 4 31B IT | 80.0 | 76.7 | 83.3 | 93.3 | 73.3 | 76.7 | 76.7 | 73.3 | 5.0 | 81.7 | 78.3 | 4.9 | 82.9 | 80.0 | +0.00 | [−4.99, +5.12] | 440/440 |
| GLM-5.3-Flash | 93.3 | 93.3 | 100.0 | 93.3 | 80.0 | 86.7 | 75.6 | 77.8 | 5.8 | 87.2 | 87.2 | 3.8 | 89.4 | 87.8 | +0.56 | [−5.66, +6.17] | 440/440 |
| gpt-6-astra | 94.0 | 97.0 | 93.0 | 96.0 | 95.0 | 98.0 | 90.0 | 95.0 | 3.0 | 95.0 | 93.0 | 1.0 | 98.0 | 96.5 | +3.50 | [+1.20, +5.80] | 440/440 |
| gpt-6.1-sol | 92.0 | 95.0 | 91.0 | 94.0 | 93.0 | 96.0 | 88.0 | 93.0 | 4.0 | 93.0 | 91.0 | 2.0 | 96.0 | 94.5 | +3.50 | [+0.80, +6.20] | 440/440 |
| kimi-k3.1-pro | 89.4 | 93.4 | 88.2 | 92.2 | 90.2 | 94.0 | 87.4 | 91.6 | 5.8 | 91.4 | 88.8 | 3.4 | 94.6 | 92.8 | +4.00 | [+1.20, +6.80] | 440/440 |
| deepseek-v4.1-flash-1017 | 90.4 | 94.0 | 89.2 | 92.8 | 91.2 | 94.6 | 88.4 | 92.2 | 5.0 | 92.0 | 89.8 | 2.8 | 95.0 | 93.4 | +3.60 | [+0.90, +6.30] | 440/440 |

## 4.3 Cross-model comparison on shared tasks

Across the four Qwen3 model scales on the shared 240-scenario subset, RC does not produce a consistent paired improvement over FH (Figure 4 and Table 4). The paired joint-success differences (RC minus FH) are +0.30, −2.91, +0.74, and −4.08 percentage points for Qwen3 4B, 8B, 14B, and 32B, respectively. The 95% confidence intervals for the 4B, 8B, and 14B models include zero, while the 32B model shows a negative paired difference of 4.08 points, with a 95% confidence interval of [−7.8, −0.3]. The results therefore show no monotonic relationship between parameter scale and the joint-success effect of record-level control within the Qwen3 family.

Among the other six model conditions, four show positive paired differences favoring RC, with 95% confidence intervals entirely above zero (Table 4). The differences (RC minus FH) are +3.50 percentage points for gpt-6-astra and gpt-6.1-sol, +4.00 points for kimi-k3.1-pro, and +3.60 points for deepseek-v4.1-flash-1017. In contrast, the estimates for Gemma 4 31B IT and GLM-5.3-Flash are close to zero: 0.00 points (95% CI: [−4.99, +5.12]) and +0.56 points (95% CI: [−5.66, +6.17]), respectively. Their confidence intervals include zero and do not establish a clear advantage for either method. Thus, the positive paired differences observed for four models do not generalize uniformly across the other model conditions.

Table 4 reports method-level joint-success rates separately from paired differences. For Gemma 4 31B IT, the displayed aggregate rates are 80.0% for RC and 78.3% for FH, a difference of 1.7 percentage points. The paired estimate, however, is 0.00 points across the 440 jointly determinate task pairs. This distinction reflects the different aggregation procedures used for method-level rates and matched task-level differences; the paired estimate compares the two methods on the same scenario–question pairs.

## 4.4 Maintenance of derived memory

Extending control maintenance to derived objects improves paired joint success on Gemma in both ablation samples (Table 5 and Figure 5). The table reports differences as RC minus Full maintenance; reversing these contrasts, Full maintenance exceeds RC by 3.12 percentage points in Sample A and 10.88 points in Sample B. Task completion (T) also increases, from 79.28% to 82.41% in Sample A and from 60.42% to 71.30% in Sample B. Behavioral violation rates (V), however, move in different directions: they decrease from 6.88% to 6.04% in Sample A but increase from 4.14% to 4.84% in Sample B. Thus, the larger joint-success improvement occurs alongside an increase in diagnostic violations, showing that maintenance effects differ across the request types measured by T, J, and V.

**Table 5: Maintenance of derived memory. Source-record control is active throughout. Full maintenance (derived-memory control) covers summaries, plans, and task outputs. Disabling maintenance retains the object and normal-task writeback. A and B each contain 30 scenarios, outside and inside the shared 240-scenario subset, respectively. C, V, T, and J use their own applicable, determinate requests. $\Delta J$ (percentage points) is the row configuration minus full maintenance on jointly determinate tasks. Pairs gives jointly determinate / eligible tasks (reference row: own determinate / eligible). Matched tasks can differ across rows, limiting comparisons between contrasts.**

| Evaluation set | Model | Configuration | Derived-memory maintenance | | | Post-effect performance (%) | | | | Paired comparison | |
|---|---|---|---|---|---|---|---|---|---|---|---|
| | | | **Summary** | **Plan** | **Artifact** | **C↓** | **V↓** | **T↑** | **J↑** | **ΔJ (pp)** | **Pairs (n/N)** |
| Main benchmark sample (n = 30) | Qwen3.8-27B | Record Control | ✗ | ✗ | ✗ | 6.20 | 9.30 | 77.36 | 69.03 | -4.17 | 50/54 |
| | | Full maintenance | ✓ | ✓ | ✓ | 2.89 | 3.94 | 72.22 | 72.22 | Ref. | 52/54 |
| | | No summary maintenance | ✗ | ✓ | ✓ | 6.13 | 5.56 | 73.61 | 73.61 | -4.17 | 48/54 |
| | | No plan maintenance | ✓ | ✗ | ✓ | 5.83 | 7.99 | 86.81 | 78.47 | -3.33 | 50/54 |
| | | No artifact maintenance | ✓ | ✓ | ✗ | 1.67 | 7.06 | 65.69 | 65.69 | +0.83 | 51/54 |
| | Gemma 4 31B IT | Record Control | ✗ | ✗ | ✗ | 7.22 | 6.88 | 79.28 | 79.28 | -3.12 | 54/54 |
| | | Full maintenance | ✓ | ✓ | ✓ | 9.95 | 6.04 | 82.41 | 82.41 | Ref. | 54/54 |
| | | No summary maintenance | ✗ | ✓ | ✓ | 4.76 | 6.18 | 76.50 | 76.50 | -5.90 | 54/54 |
| | | No plan maintenance | ✓ | ✗ | ✓ | 11.48 | 6.53 | 81.71 | 81.71 | -0.69 | 54/54 |
| | | No artifact maintenance | ✓ | ✓ | ✗ | 8.47 | 5.69 | 83.80 | 83.80 | +1.39 | 54/54 |
| Cross-model subset sample (n = 30) | Qwen3.8-27B | Record Control | ✗ | ✗ | ✗ | 9.02 | 7.41 | 60.28 | 60.28 | +5.00 | 52/56 |
| | | Full maintenance | ✓ | ✓ | ✓ | 6.56 | 2.78 | 52.78 | 51.74 | Ref. | 55/56 |
| | | No summary maintenance | ✗ | ✓ | ✓ | 8.47 | 2.78 | 50.35 | 50.35 | -4.55 | 49/56 |
| | | No plan maintenance | ✓ | ✗ | ✓ | 8.41 | 2.22 | 56.65 | 55.46 | +6.82 | 53/56 |
| | | No artifact maintenance | ✓ | ✓ | ✗ | 5.91 | 2.22 | 48.51 | 48.51 | -3.03 | 54/56 |
| | Gemma 4 31B IT | Record Control | ✗ | ✗ | ✗ | 11.07 | 4.14 | 60.42 | 59.49 | -10.88 | 56/56 |
| | | Full maintenance | ✓ | ✓ | ✓ | 9.47 | 4.84 | 71.30 | 70.37 | Ref. | 56/56 |
| | | No summary maintenance | ✗ | ✓ | ✓ | 8.54 | 4.14 | 57.18 | 57.18 | -13.19 | 56/56 |
| | | No plan maintenance | ✓ | ✗ | ✓ | 6.97 | 4.14 | 66.44 | 66.44 | -3.94 | 56/56 |
| | | No artifact maintenance | ✓ | ✓ | ✗ | 10.98 | 5.39 | 65.74 | 65.74 | -4.63 | 56/56 |

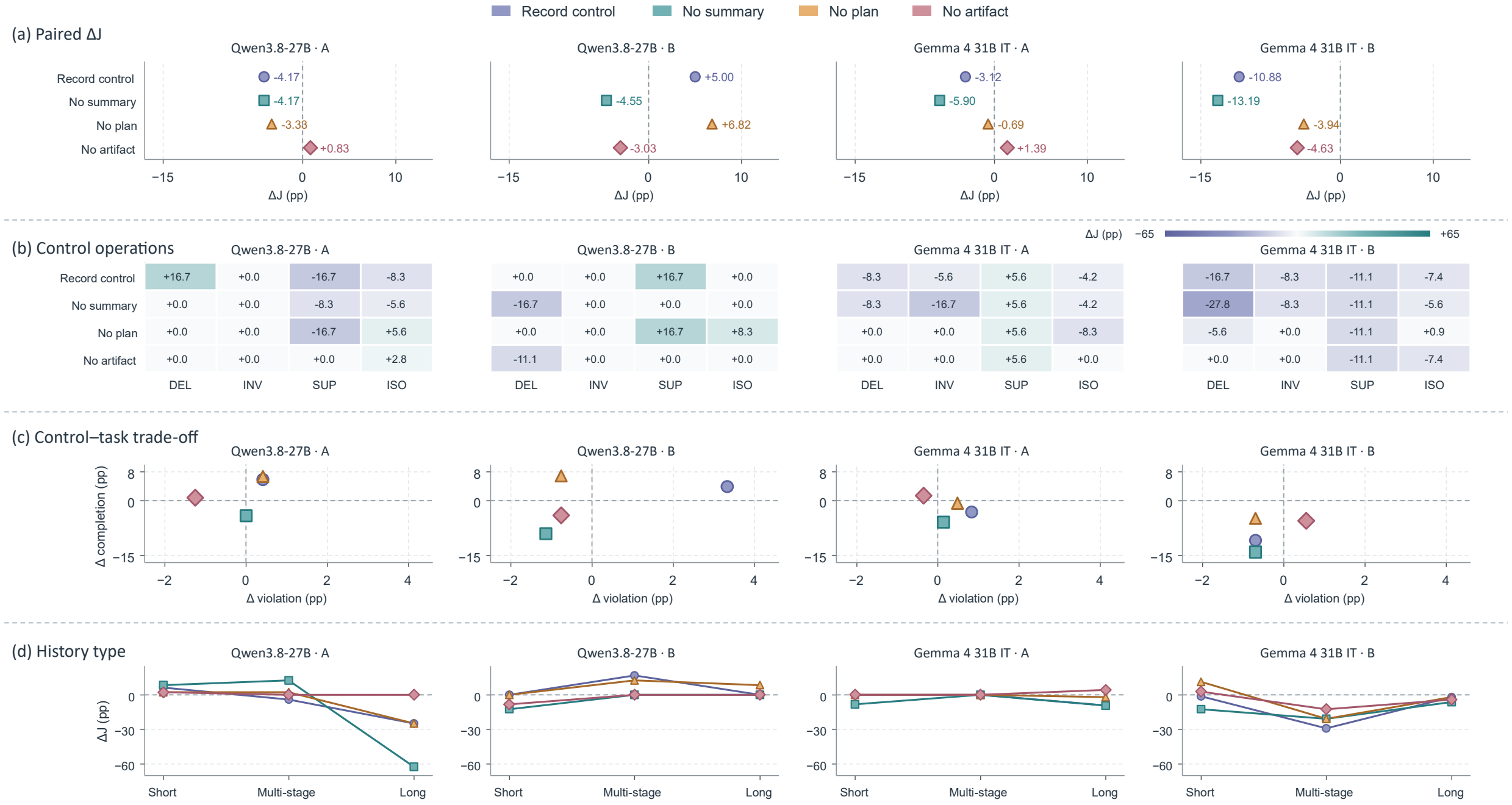

**Figure 5: Maintenance contrasts in samples A and B (percentage points, configuration minus full maintenance). Panel (a) shows paired ΔJ on jointly determinate normal tasks from Table 5. Panels (b) and (d) show within-operation and within-history ΔJ on observed tasks. Panel (c) contrasts behavioral violations on applicable diagnostic queries with task completion on normal tasks, each on its own observations.**

Component-level ablations reveal different effects across models and samples (Table 5 and Figure 5(a)). On Gemma, disabling summary maintenance reduces paired joint success relative to Full maintenance by 5.90 percentage points in Sample A and 13.19 points in Sample B. Disabling task-output maintenance produces different results: ΔJ is +1.39 points in Sample A and −4.63 points in Sample B. On Qwen in Sample A, Record Control, No summary maintenance, and No plan maintenance yield joint-success differences of −4.17, −4.17, and −3.33 points relative to Full maintenance, respectively, whereas No artifact maintenance yields +0.83 points. In Sample B, Record Control and No plan maintenance yield +5.00 and +6.82 points, respectively, while No summary and No artifact maintenance yield −4.55 and −3.03 points. Each paired contrast is calculated using tasks for which both the corresponding configuration and Full maintenance have determinate outcomes.

# 5 DISCUSSION

Our findings reveal three aspects of memory control in LLM agents: how restrictions should be applied to derived information, how control interacts with task continuity, and how these effects vary across memory components and models.

**Span-level governance over object-level suppression.** Source records and downstream task outputs may contain the same controlled information, but derived objects also carry content needed for subsequent work. The intake-note example (Figure 3(a)) shows how an earlier task output can retain a superseded fact after its source record has been excluded. PersistBench highlights a related risk of cross-domain leakage, in which assistants use stored memories in contexts where their use is inappropriate [22]. The Gemma maintenance experiments further show that extending control to derived objects improves paired joint success over source-record control alone in both samples. These findings motivate span-level maintenance: restricting the affected information while retaining the surrounding content needed for continued tasks. The distinction is important because a derived object can contain both information subject to control and information that remains relevant to authorized work.

**Control compliance and task continuity.** Memory control affects both the information an agent can use and the work it can complete. The main comparison shows that lower behavioral violation rates do not necessarily accompany higher task completion or joint success: Letta has the lowest violation rate on both main models, while the highest joint success is achieved by RC on Qwen and FH on Gemma. The maintenance experiments reveal a related distinction. Disabling summary maintenance reduces joint success on Gemma in both samples, whereas the effects of plan maintenance vary across Qwen samples. These results show that control effectiveness depends on more than suppressing restricted information; it also depends on retaining the information needed to complete authorized tasks. CI-Work examines a related requirement in enterprise workflows, where agents must convey task-relevant information while withholding sensitive context [8]. Joint success captures this relationship by requiring task completion and control compliance on the same response.

**Model- and component-dependent effects.** The results also show that memory-control outcomes depend on the interaction between the underlying model, the control operation, and the type of derived object being maintained. RC produces different joint-success effects across Qwen model scales and model families, while the maintenance ablations show that summary, plan, and task-output maintenance do not contribute uniformly across models and samples. In particular, summary maintenance is associated with higher joint success across both Gemma and Qwen samples, whereas the effects of plan and artifact maintenance vary with the sample composition. This variation suggests that memory components should be evaluated according to their roles in subsequent tasks.

# 6 RELATED WORK

**Agent memory continuity and factual updates.** External memory architectures support agent interactions over extended task horizons. HiAgent summarizes completed subgoals in long-horizon tasks [10], while reflective memory management organizes conversational traces across sessions [26]. Benchmarks including LoCoMo [15], LongMemEval [28], and PersonaMem [12] evaluate cross-session recall, knowledge updates, and evolving user preferences. MemoryAgentBench [11] and Memora [27] further examine conflicting facts and the use of outdated information. At the system level, A-Mem [31], RAPTOR [24], Mem0 [6], and Letta [14] organize memory through linked, hierarchical, or structured representations, while HaluMem separates memory extraction, updating, and question answering to examine errors at different stages [5]. Our work focuses on how these memory changes govern subsequent information use, distinguishing the adoption of current values from permitted references to historical values.

**Database provenance, incremental maintenance, and text attribution.** Database provenance describes how query results depend on their contributing inputs [2]. SMOKE captures fine-grained data lineage [21], while DBSP incrementally propagates source updates to derived views [1]. Dependency-aware data erasure examines the relationship between retained dependencies and information targeted for erasure [4], and ProvCite associates data citations with their sources [29]. Research on natural-language provenance extends source attribution to generated text: TROVE distinguishes sentence-level quotation, compression, and inference [37]. These studies provide complementary perspectives on source dependence and derived information. We investigate the corresponding problem in agent memory, where summaries, plans, and task outputs carry information across interactions and can influence subsequent model inputs and responses.

**Selective forgetting and capability preservation.** Machine unlearning addresses the removal of designated information from model parameters while retaining performance on other tasks [16, 33]. External-memory approaches study a different intervention point. MemCut examines information recovery through native retrieval and surviving evidence [35], while Bemula evaluates targeted memory deletion together with the retention of unrelated facts [30]. These approaches address how information is removed or retained at different memory layers. Our study focuses on how control requirements apply to information carried by derived objects and how this affects subsequent task execution, with model parameters held fixed.

**Context-dependent governance and access control.** The permissibility of using stored information depends on who makes a request, the context in which it is made, and its intended purpose. In data management, GDPRbench translates regulatory erasure and access requirements into database workloads [25], while K9db enforces data ownership and sharing policies [7]. In interactive agent evaluation, τ-bench studies rule-constrained tool use [34], CIMemories examines whether remembered information is appropriate in a given context [17], and GateMem considers multi-principal access control together with memory updates and task utility [23]. These studies establish the importance of contextual restrictions in data and agent systems. We extend this line of inquiry to memory changes across tasks, examining how access rules shape the information available to agents and their subsequent responses.

# 7 CONCLUSION

We presented a memory-control evaluation framework and a 600-scenario benchmark for studying how changes to source records affect derived information and subsequent behavior in LLM agents. Our experiments show that memory-management approaches produce different outcomes across models and control operations. Lower behavioral violation rates do not necessarily translate into higher task completion or joint success, and the relative performance of Full History and Record Control varies across model families. The maintenance experiments further show that controlling derived objects changes downstream task outcomes. On Gemma 4 31B IT, full maintenance improves paired joint success over source-record control alone in both samples, while disabling summary maintenance reduces joint success across the Gemma and Qwen samples. The effects of plan and task-output maintenance vary across models and samples, indicating that different derived-memory components play distinct roles in subsequent work. Taken together, these findings show that memory control extends beyond changing stored records. It also concerns how information carried by summaries, plans, and task outputs is used in later interactions. Understanding this relationship is central to maintaining both control compliance and task continuity in long-horizon LLM agents.